\documentclass[11pt]{article}
\usepackage[margin=1in]{geometry}
\usepackage[T1]{fontenc}
\usepackage{mathptmx}
\usepackage{amsmath,amssymb}
\usepackage{graphicx}
\usepackage{booktabs}
\usepackage{array}
\usepackage[hidelinks]{hyperref}
\usepackage[font=small,labelfont=bf]{caption}

\newcommand{\WB}{\mathrm{W\text{-}bMAE}}

\title{From four electrodes to minutes-ahead forecasts:\\ streaming, transferable and personal EEG models\\[6pt]
\large First-place solution, Track 3 (Sleep Onset), EEG/EMG Foundation Challenge 2026}

\author{Jesse Rong$^{1,*}$ \qquad Chen Sun$^{2,*}$\\[4pt]
\small $^{1}$Department of Biomedical Engineering, Carnegie Mellon University, Pittsburgh, PA, USA\\
\small $^{2}$Department of Biomedical Engineering, University of Southern California, Los Angeles, CA, USA\\
\small $^{*}$Equal contribution. Team \texttt{cool\_eeg\_winner}.
}
\date{}

\begin{document}
\maketitle

\begin{abstract}
We describe the winning solution of Track~3 (sleep onset) of the EEG/EMG Foundation Challenge 2026. From a stream of 5-second
windows recorded at home with a four-electrode consumer headband, a model must state, at every window, how many seconds remain until
the first epoch of N2 sleep. The score is a range-weighted mean absolute error that counts errors close to sleep onset up to ten times
more than errors far from it. Our system is a streaming mixture of 74 compact causal networks in six families that read the same EEG
through complementary views: raw waveforms, spectrograms and inter-electrode coherence, 413 engineered features, the stage
probabilities of our own sleep stager, and ten minutes of context. The families are fused into one predictive distribution, which a
time-dependent, cost-aware quantile rule turns into an answer. A calibration-free personalisation layer recognises returning users
from 30~s of EEG and blends in networks fine-tuned on their earlier nights; on held-out nights it improves known users by 0.8~s per night
at a cost of 0.1~s for new users. Outside data from 12 public sleep datasets (1,882 people; 4,427 countdown episodes, 991~h; 1,798~h of
staged nights) entered training only after montage, spectral and amplitude harmonisation and a twin test for each model family. The
final package scored 31.59~s on the sealed test set, first of 215 ranked entries, and passed the organizers' reproducibility audit.
\end{abstract}

\section{Introduction}
Consumer EEG headbands are worn at home, night after night, by the same people. That makes them a natural platform for forecasting
brain-state transitions: knowing minutes ahead when a person will fall asleep is useful for sleep coaching, for timing interventions
in insomnia treatment, and for any device that should act before, not after, a change of state. Track~3 of the EEG/EMG Foundation
Challenge 2026 posed this problem in its plainest form: from four channels of a Muse headband, streamed window by window, predict the
time to the first epoch of N2 sleep \cite{challenge}.

Three properties of the task shaped our solution. First, the score is asymmetric in time: an error in the last 40 seconds before sleep
costs far more than the same error ten minutes earlier, so the model, the loss and the decoding must all follow the metric. Second,
half of the score comes from new nights of people present in the training data, and about 40\,\% of the variation in time to sleep lies
between people, so a model that knows who is wearing the headband has an advantage, provided it costs nothing for strangers. Third,
the headband release is small (112~h), while public sleep recordings from other devices are an order of magnitude larger but differ in
montage, spectrum, amplitude and protocol.

Our contributions are:
\begin{itemize}
\item a \textbf{streaming mixture} of six families of compact causal networks that see the same signal through complementary views
      and output full predictive distributions (Section~\ref{sec:method});
\item \textbf{personalisation without calibration}: an identifier that recognises returning users from their EEG alone and a
      confidence-weighted blend of per-person networks, safe for new users (Section~\ref{sec:person});
\item a \textbf{cost-aware decoding} rule that reads a time-dependent quantile from the mixed distribution (Section~\ref{sec:decode});
\item a \textbf{transfer protocol} for outside data that harmonises each dataset to the target device and admits it per model family
      only where a twin test shows it helps (Section~\ref{sec:data}).
\end{itemize}

\section{Task and score}\label{sec:task}
The public release holds 540 home recordings from 203 people, recorded with four electrodes (TP9, AF7, AF8, TP10) referenced to Fpz at
128~Hz \cite{muse}. Windows of 5~s (640 samples) arrive in order. For each window ending at time $t$ the target is
$y_t=\min(T_{\mathrm{N2}}-t,\,600)$~s, where $T_{\mathrm{N2}}$ is the start of the first N2 epoch. Sealed test streams need not begin
at the start of a recording.

For one recording, the absolute errors are averaged within four ranges of the true time left, $[0,40)$, $[40,90)$, $[90,300)$ and
$[300,600]$~s, and the non-empty ranges are combined with weights $w=(10,5,3,1)$:
\begin{equation}
\WB_r=\frac{\sum_{b}w_b\,\mathrm{MAE}_{r,b}}{\sum_{b\,:\,\text{non-empty}}w_b}.
\end{equation}
The score averages $\WB_r$ over the recordings of returning people (new nights of people in the training data) and over the
recordings of people never seen, then averages the two means. Table~\ref{tab:cost} shows what this implies for a single window: the
same 60-second error costs 3.99~s of the night's score near sleep and 0.07~s far from it. Answering a constant 35~s, the best constant,
scores 60.7~s on the 40 public test nights.

\begin{table}[t]
\centering
\caption{The same 60-second error on one window, priced by the score: what it adds to its night's $\WB$, averaged over the 40 public
test nights (using each night's share of windows per range).}\label{tab:cost}
\begin{tabular}{lcccc}
\toprule
True time left & 0--40~s & 40--90~s & 90--300~s & 300--600~s\\
\midrule
Range weight & 10 & 5 & 3 & 1\\
Cost of one 60~s miss & 3.99~s & 1.67~s & 0.23~s & 0.07~s\\
\bottomrule
\end{tabular}
\end{table}

\section{Method}\label{sec:method}
\begin{figure}[t]
\centering
\includegraphics[width=\linewidth,page=1]{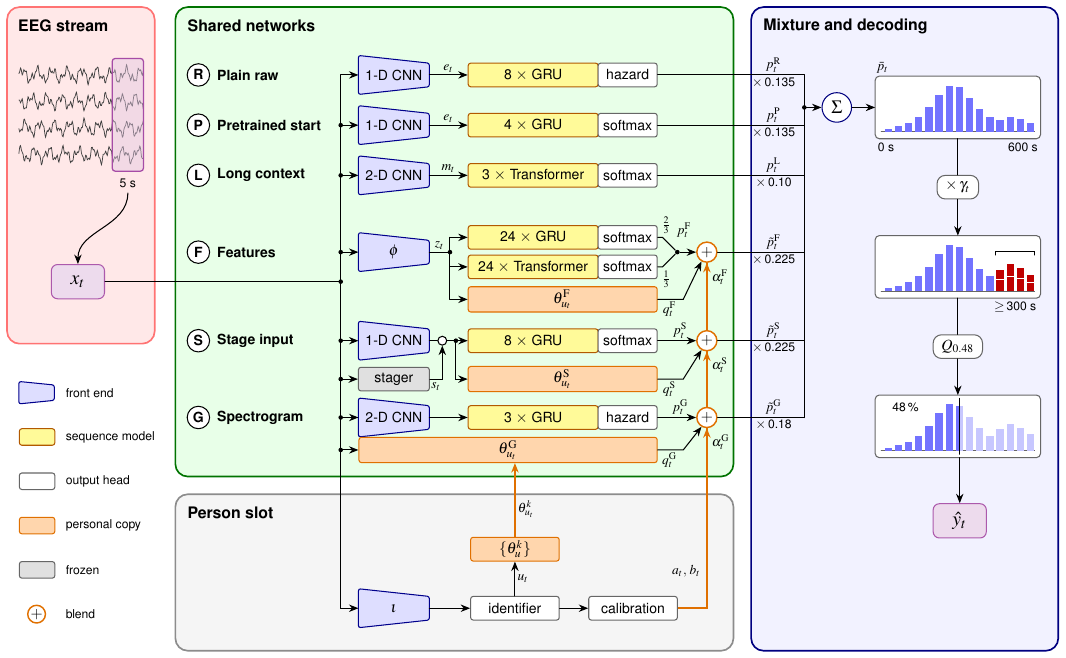}
\caption{The system on one window. Each of six families of shared networks turns the stream so far into a distribution $p_t$ over 15
ranges of the time left. In three families a person slot blends in the distribution $q_t$ of networks fine-tuned on the recognised
person $u_t$ with weight $\alpha_t$. The families are mixed with fixed weights $w_k$; the far ranges are scaled by $\gamma_t$ and the
answer $\hat y_t$ is the $\kappa$-quantile of the result. Histograms are sketches.}\label{fig:arch}
\end{figure}

\begin{figure}[t]
\centering
\includegraphics[width=\linewidth,page=2]{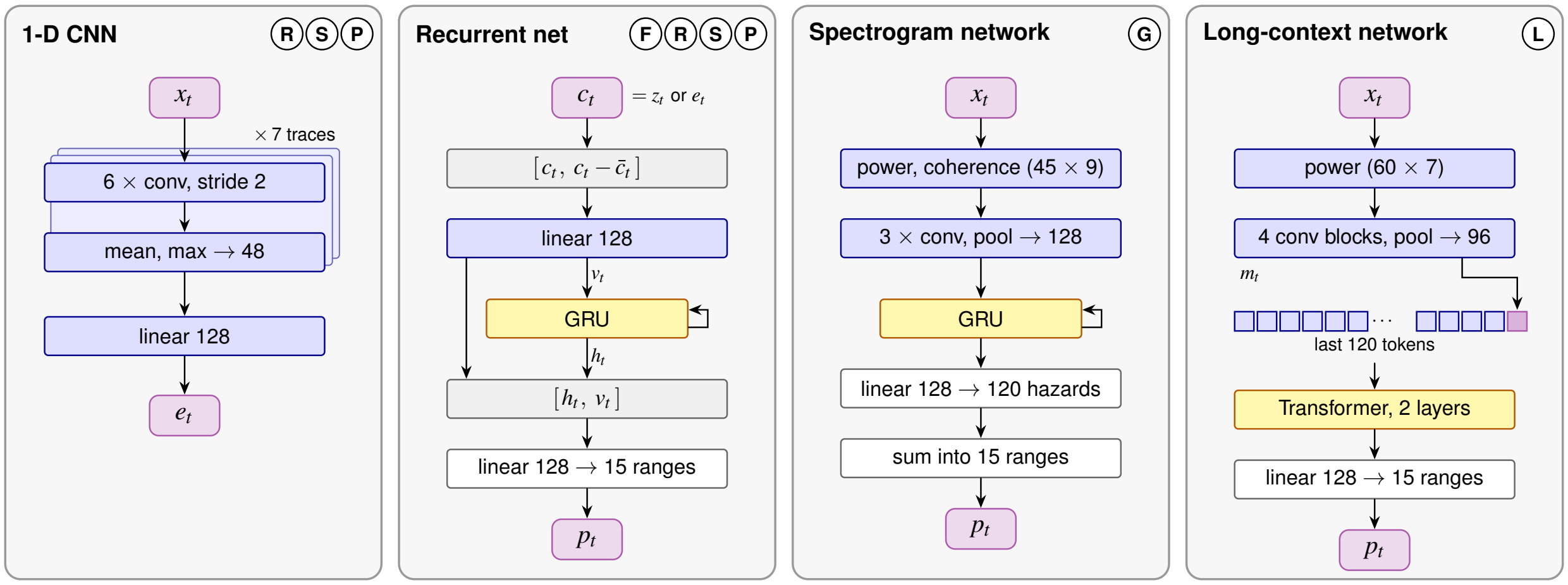}
\caption{Building blocks of the families: a per-trace 1-D CNN encoder, a recurrent read-out on the window code and its deviation from
the running mean, the spectrogram network with a hazard output, and the long-context transformer over the last 120 windows.}\label{fig:modules}
\end{figure}

Every network is causal and stateful: it updates once per window using only that window and what came before it, and all state is
reset between recordings. Each outputs a distribution over 15 ranges of the time left, from under 10~s to 600~s or more
(Figure~\ref{fig:arch}). Table~\ref{tab:families} lists the families.

\begin{table}[t]
\centering
\caption{The six families. $w$: weight in the mixture; nets: networks averaged inside the family; personal: per-person networks.}\label{tab:families}
\small
\begin{tabular}{@{}l c c >{\raggedright\arraybackslash}p{4.3cm} >{\raggedright\arraybackslash}p{3.7cm} c@{}}
\toprule
Family & $w$ & Nets & Input & Network & Personal\\
\midrule
Features & 0.225 & 48 & 413 engineered features per window (spectra, amplitudes, blinks, slow eye movements, spindles) & 24 GRUs (hidden 64), 24 causal transformers (3 layers, width 96) & 6 per person\\
Stage input & 0.225 & 8 & Raw traces + 20 stage log-probabilities from our frozen stager & 1-D CNN, GRU & 2 per person\\
Spectrogram & 0.18 & 3 & Log-spectrograms, coherence of electrode pairs, 20-s low-frequency spectrum & 2-D CNN, GRU (128), hazard head & 2 per person\\
Plain raw & 0.135 & 8 & Seven traces (4 electrodes + 3 differences), low-pass, asinh-compressed & 1-D CNN, GRU (96), hazard head & --\\
Pretrained start & 0.135 & 4 & Raw traces; all layers initialised from our stager & 1-D CNN, GRU & --\\
Long context & 0.10 & 3 & Last 120 windows (10 min), one spectral token per window & 2-layer transformer (width 96) & --\\
\midrule
Total & 1.00 & 74 & & & 10 per person\\
\bottomrule
\end{tabular}
\end{table}

\paragraph{Views of one signal.} The families differ in what they read. The feature family reads 413 engineered features per window
and adds three sliding views shifted by 1.25, 2.5 and 3.75~s inside the previous window (weight 0.5 for the delivered window's own
view). The raw families read the waveforms through a shared six-block 1-D CNN per trace, fused to a 128-dimensional window code; the
recurrent read-out sees the code and its deviation from a running mean. The plain-raw and spectrogram families predict a hazard for
each 5-s bin of the time left (120 bins), which is summed into the 15 ranges. The stage-input family also receives the stage
probabilities of a frozen sleep stager trained by us on staged full nights, and the pretrained-start family starts from that stager's
weights. The long-context family tokenises each window's spectrum and runs a causal transformer over the last ten minutes.

\subsection{Personalisation without calibration}\label{sec:person}
\begin{figure}[t]
\centering
\includegraphics[width=\linewidth]{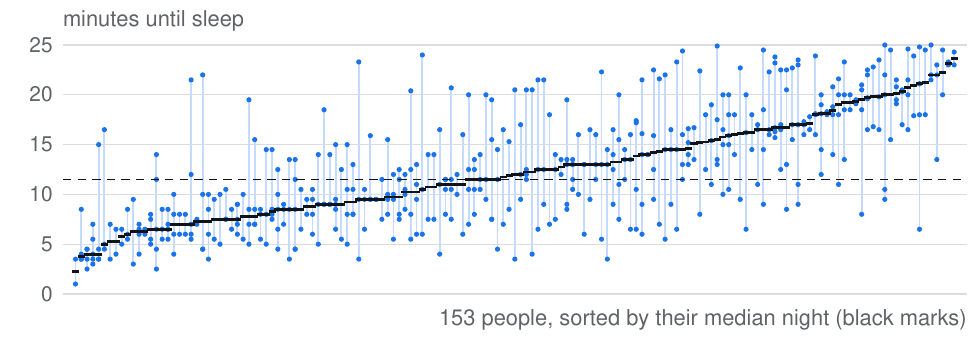}
\caption{People differ, and so do their nights. Minutes until sleep for every night of the 153 people with two or more public nights
(490 nights), sorted by each person's median (black marks); dashed line: the overall median, 11.5~min.}\label{fig:people}
\end{figure}

Recordings differ more between people than between nights of one person (Figure~\ref{fig:people}): about 40\,\% of the variance of the
time to sleep is between people. The system therefore works out who is wearing the headband and hands part of the work to networks
trained on that person, without any labelled calibration session.

\paragraph{Identify.} A 203-class logistic regression reads 1,868 coherence and spectral features per window and accumulates evidence
over the stream. From the 6th window (30~s) on, it holds a best match $u_t$ and a calibrated confidence $a_t\in[0,1]$, a logistic
function of the posterior, the number of windows seen and the margin over the runner-up.

\paragraph{Personal networks.} Each of the 153 people with at least two public nights has ten small networks, each copied from a shared
network and fine-tuned on that person's nights only (AdamW, learning rate $10^{-3}$, 40 steps for the feature slot and 20 for the
others). The feature slot holds two GRUs from an earlier base, two from the shared feature GRUs and two causal transformers; the
spectrogram slot holds two networks; the stage slot holds two stage-input networks with only their sequence layers tuned.

\paragraph{Blend.} In three families the output becomes $(1-\alpha_t)\,p_t+\alpha_t\,q_t$, with $\alpha_t=\min(1,1.3\,a_t)$ for the
features, $\min(1,0.7\,b_t)$ for the spectrogram and $\min(1,0.5\,b_t)$ for the stage input, where $b_t$ is a confidence decided at
windows 6, 12 and 36; the stage slot is used only while that family's own median answer is above 90~s. For a person outside the
training data the confidence stays low, the weights stay near zero, and the shared mixture answers almost alone. We found that
\emph{variety pays, number does not}: more personal networks of a kind already present did not help, while each new kind (a different
base network, then transformers) did. In a product the user's account would replace the identifier; the few-night fine-tuning and the
confidence-weighted blend carry over unchanged.

\subsection{Cost-aware decoding}\label{sec:decode}
The family distributions are averaged with the fixed weights of Table~\ref{tab:families}. The probability mass of the ranges starting at
300~s or more is multiplied by $\gamma_t=0.75+1.5\max(0,\,1-t/900\,\mathrm{s})$, where $t$ is the time since the stream began, and the
distribution is renormalised; early in a stream sleep is usually still far away. The answer is the $\kappa=0.48$ quantile, read with
uniform density inside each range: just under the median, because underestimating is cheaper than overestimating when sleep is near.

\section{Data and training}\label{sec:data}
\subsection{Transfer from public sleep data}
The headband release holds 112~h. Public sleep recordings are far larger but come from other devices, so every outside dataset passed
four steps before it could enter training (Table~\ref{tab:data}).
\begin{enumerate}
\item \textbf{Harmonise.} Each montage is mapped onto the four Muse positions (for example F7--Fpz into the AF7 slot); traces a dataset
lacks are masked, and its feature rows carry only the columns its channels support. Outside recorders carried up to 40 times more power
below 1~Hz than the headband, relative to the theta band; a first-order 2.8~Hz high-pass removes this recorder-specific drift for the
long-context family, the stager and the pretrained start. Gains are matched to the headband per episode (long context) or per dataset
(pretraining), and engineered features are standardised with each dataset's own statistics.
\item \textbf{Shape to the task.} From each night we keep only countdown episodes: the stretch before the first N2 and, where a sleeper
wakes and returns to N2, the stretch before the return. Two candidate datasets without a lights-off marker were not used: in the stretch
we would have kept, 92--94\,\% of epochs were wake.
\item \textbf{Check.} Duplicate nights were removed (eight ISRUC subgroup-II nights identical to subgroup-I nights; two scorings of one
CAP night), 28 ISRUC nights with a tenfold amplitude error were repaired, and we checked in every dataset that alpha power falls
towards N2 as expected. Shifting the outside onset labels by 60--300~s made the feature family monotonically worse, so the human-scored onsets were
kept as they are.
\item \textbf{Twin test, per family.} A dataset stayed in a family only if that family trained with it beat an identical twin trained
without it on our validation folds. The feature and long-context families gained from outside data; the plain-raw and spectrogram
families did not and train on headband data alone.
\end{enumerate}

\begin{table}[t]
\centering
\caption{Outside data in the final model. Episodes: countdown episodes (first onsets and re-onsets) in the feature pool and in the
long-context pool; stager: staged full nights for the stager and the pretrained start. Dreem counts DOD-H and DOD-O together.
$^{\dagger}$Rows are rounded; the total is the exact sum.}\label{tab:data}
\small
\begin{tabular}{@{}l r r r r r r@{}}
\toprule
 & & \multicolumn{2}{c}{Feature family} & \multicolumn{2}{c}{Long context} & Stager\\
\cmidrule(lr){3-4}\cmidrule(lr){5-6}\cmidrule(lr){7-7}
Dataset & People & Episodes & Hours & Episodes & Hours & Hours\\
\midrule
BOAS \cite{boas} & 100 & 518 & 96 & 127 & 44 & 1,001\\
Wearanize+ \cite{wearanize} & 100 & 280 & 61 & 100 & 34 & 797\\
PhysioNet/CinC 2018 \cite{cinc2018,physionet} & 973 & 973 & 231 & 973 & 231 & --\\
HMC \cite{hmc} & 150 & 150 & 36 & 150 & 36 & --\\
COVISLEEP \cite{covisleep} & 83 & 83 & 34 & 83 & 34 & --\\
OpenNeuro ds007181 \cite{ds007181} & 57 & 57 & 14 & 57 & 14 & --\\
Sleep-EDF Expanded \cite{sleepedf,physionet} & 100 & 1,034 & 228 & 1,034 & 228 & --\\
Dreem DOD-H/DOD-O \cite{dreem} & 80 & 493 & 89 & 493 & 89 & --\\
ISRUC-Sleep \cite{isruc} & 109 & 819 & 157 & 819 & 157 & --\\
EESM19 \cite{eesm19} & 20 & 75 & 18 & 189 & 30 & --\\
OSF nap EEG \cite{napeeg} & 15 & -- & -- & 26 & 5 & --\\
CAP Sleep Database \cite{cap,physionet} & 95 & -- & -- & 376 & 88 & --\\
\midrule
Total & 1,882 & 4,482 & 964 & 4,427 & 991$^{\dagger}$ & 1,798\\
\bottomrule
\end{tabular}
\end{table}

\subsection{Losses, augmentation and optimisation}
\paragraph{Losses follow the metric.} Every window's loss is weighted as in the score (10/5/3/1) and normalised per training sequence.
The feature family minimises the continuous ranked probability score \cite{crps} plus 0.5 times the cross-entropy over the ranges; the
plain-raw and spectrogram families minimise the negative log-likelihood of their hazards; the other families use cross-entropy, with
auxiliary heads on the uncapped time left or on four coarse regions.
\paragraph{Augmentation.} Left--right electrode mirroring, per-electrode gain jitter $\exp(0.15\,\mathcal N(0,1))$, dropping of whole
traces (probability 0.2--0.3 per trace and sequence), of coherence pairs and of the low-frequency input, masking of frequency stripes and of tokens in the long
context, four window grids offset by 1.25~s, and random stream starts, since sealed streams need not begin at the start of a recording.
\paragraph{Optimisation.} AdamW \cite{adamw} with a one-cycle schedule \cite{onecycle} (10\,\% warm-up), gradient clipping at 1.0,
fixed training lengths without early stopping, and an exponential moving average of the weights (0.998) for most families. Training the
final networks took about 28 minutes on one NVIDIA GH200 GPU and about 75 CPU core-hours.
\paragraph{Validation.} Ten folds mirror the sealed split: five hold out whole people and five hold out one night of a person who keeps
other nights in training. Networks, snapshots, mixture weights and decoding constants were chosen on out-of-fold predictions over a range
of assumed stream starts. The final networks were retrained on all 540 recordings.

\section{Results}\label{sec:results}
\paragraph{Sealed test.} The final package scored 31.59~s (seen/unseen macro W-bMAE) on the sealed test set, first of 215 ranked entries,
and ran the sealed evaluation in 2,578~s within the 3,600~s limit. Retraining the package from public data with the audit bundle reproduces it: on the 40 public test recordings the submitted package
scores 26.02~s and two retrains with the same seeds score 26.02 and 25.99~s. With the submitted settings, the out-of-fold score on the public recordings is 35.92~s for streams starting at the recording
start and 30.43~s for uniformly random starts; both are somewhat optimistic, as the settings were chosen on these folds.

\paragraph{Personalisation.} Table~\ref{tab:person} compares the final model with the same mixture without its personal networks, on
held-out nights streamed from the recording start. Returning people gain 0.8~s per night; people never seen lose 0.1~s, when the
identifier matches them to someone else.

\begin{table}[t]
\centering
\caption{Mean night score (W-bMAE, seconds, lower is better) on held-out nights streamed from the recording start: final model vs the
shared networks alone.}\label{tab:person}
\begin{tabular}{lccc}
\toprule
 & Nights & Shared networks alone & Final model\\
\midrule
Returning people (held-out nights) & 490 & 35.53 & 34.74\\
People never seen (held-out people) & 540 & 36.95 & 37.10\\
\bottomrule
\end{tabular}
\end{table}

\begin{figure}[t]
\centering
\includegraphics[width=\linewidth]{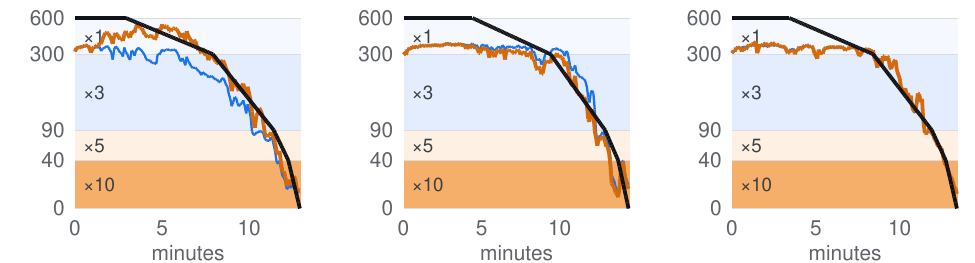}
\caption{Three held-out nights on the score's own scale: each range of the true time left is drawn with height proportional to its
weight times its width, so one second of error is drawn ten times taller near sleep than far from it. Black: true seconds until sleep;
orange: final model; blue: shared networks alone. Left and middle: two returning people (night scores 18.6 and 28.1~s, against 30.2 and
31.2~s without the personal networks); right: a person never seen (16.5~s). Nights chosen to illustrate the method.}\label{fig:examples}
\end{figure}

\section{Discussion}
The solution combines three ideas that transfer beyond sleep onset. Several compact networks reading one signal through different views
and fused as distributions outperformed every single family on our folds. Personalisation without a calibration
session turned the strong between-person structure of the task into a gain for returning users at a small cost for new ones; it needs
at least two earlier nights per person, and in deployment the user's account would make identification unnecessary. Outside data helped
only after harmonisation to the target device and only for some families, which argues for admitting data per model rather than pooling
it everywhere. Decoding a cost-aware quantile from a full distribution, instead of training on a point loss, let the same networks serve
the asymmetric metric directly.

\section*{Acknowledgements}
We thank the organizers of the EEG/EMG Foundation Challenge 2026 and Muse for the data and the competition, and the groups behind the
public sleep datasets used in training. We thank Zhikai Li for discussions and ideas during the challenge.
Wearanize+: Data were provided (in part) by the Radboud University, Nijmegen, The Netherlands.

\section*{Data and code availability}
All training data are public (Table~\ref{tab:data}; Muse release NEMAR nm000287 v1.0.0). 

\end{document}